\documentclass[10pt,twocolumn,letterpaper]{article}
\PassOptionsToPackage{table}{xcolor}
\usepackage[pagenumbers]{cvpr}
\usepackage{multirow}
\usepackage[T1]{fontenc}
\usepackage{microtype}

\DeclareMathOperator{\softmax}{softmax}

\definecolor{cvprblue}{rgb}{0.21,0.49,0.74}
\usepackage[pagebackref,breaklinks,colorlinks,allcolors=cvprblue]{hyperref}
\title{ST2Nav: Learning Spatio-Temporal Relations for\\ Topological Vision-and-Language Navigation}
\author{Jiankun Peng, Yuechuan Ma, Xinghao Chen, Jufeng Yang, Jing Han, Ming Gao, Jianyuan Guo}

\makeatletter
\apptocmd{\@maketitle}{\noindent\begin{minipage}{\textwidth}
\centering
\captionsetup{hypcap=false}
\includegraphics[width=0.95\textwidth]{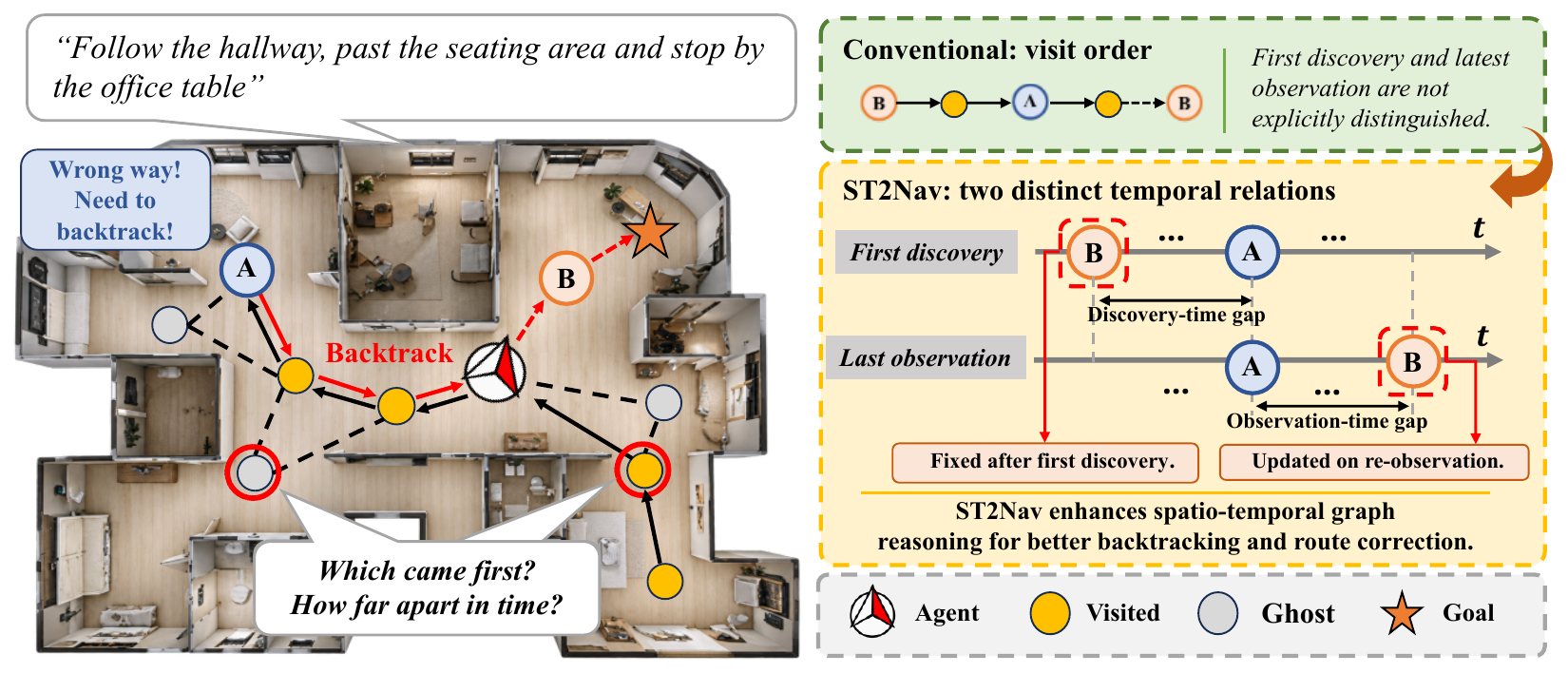}
\captionof{figure}{\small{\textbf{Motivation of ST2Nav.} \textbf{Left:} When backtracking from A to continue toward B, spatial connectivity alone does not distinguish waypoints discovered earlier from those observed more recently. \textbf{Right:} A schematic comparison of temporal representations. Conventional visit-order encoding does not explicitly distinguish first discovery from last observation. ST2Nav models two complementary temporal relations between nodes: which node was discovered first and which was observed more recently, together with their respective time gaps. These relations enrich spatial connectivity with temporal context, supporting better backtracking and route correction.}}
\label{fig:teaser}
\end{minipage}\par
\vspace{\baselineskip}

}{}{%
  \PackageError{ST2Nav}{Unable to attach the first-page teaser}{}
}
\makeatother
\begin{document}
\maketitle
\begin{abstract}
Online topological maps support long-range planning for vision-and-language navigation in continuous environments. During exploration and backtracking, previously discovered locations may be observed again, causing first-discovery order to differ from last-observation order. Spatial distances and node-wise step encodings do not explicitly distinguish these two aspects of exploration history. The challenge is to transform recorded temporal differences into contextual representations that inform navigation decisions. We propose \textbf{ST2Nav}, a spatio-temporal relation learning framework that couples temporal reasoning with topological planning. During training, \textbf{Masked Temporal Relation Recovery (MTR)} leverages visual-linguistic context to reconstruct discretized first-discovery and last-observation intervals for masked node pairs. Rather than treating timestamps as static lookup indices, MTR produces differentiable soft relation embeddings that are injected into \textbf{Spatio-Temporal Graph-Aware Self-Attention (ST-GASA)} alongside shortest-path spatial biases. This coupling allows task-level navigation gradients to directly regularize temporal relation learning and upstream node representations within a single forward pass. At inference, ST2Nav bypasses the recovery heads and directly queries recorded relations, preserving spatio-temporal reasoning with negligible overhead. Experiments on R2R-CE, RxR-CE, and a real robot demonstrate consistent gains over the backbone.
\end{abstract}

\section{Introduction}
\label{sec:intro}
Vision-and-language navigation (VLN) requires an embodied agent to follow natural-language instructions through unseen environments~\cite{anderson2018vln,fried2018speaker,tan2019envdrop,wang2019rcm,wang2022marky,wang2023scalevln}. In continuous environments (VLN-CE), the agent must execute physical motions and navigate around obstacles without a predefined navigation graph~\cite{krantz2020beyond,krantz2021waypoint,hong2022bridging}. Beyond grounding instructions in visual observations, successful navigation requires persistent environmental memory and long-range planning: an agent must compare alternative routes and reconsider earlier choices as exploration unfolds~\cite{ma2019selfmonitoring,ma2019regretful,chen2021hamt}.

Recent VLM-based navigation methods benefit from the rich semantic knowledge and visual-language understanding acquired through large-scale multimodal pretraining~\cite{zhang2025uninavid,wei2025streamvln,zeng2026janusvln}. However, preserving useful historical observations over long trajectories creates a trade-off between memory coverage and computational cost, while large-model inference can be demanding for embodied systems. Map-based hierarchical methods offer a compact, explicit spatial memory and separate high-level planning from low-level execution~\cite{chen2021topological,chen2022duet,an2024etpnav}. In particular, online topological planners organize visited locations and unexplored frontiers into an evolving graph, enabling global candidate selection and efficient backtracking. ETP-R1 further strengthens this framework through expanded pretraining and reinforcement fine-tuning~\cite{ye2025etpr1}.

Despite these advances, the explicit pairwise structure used by graph attention remains primarily spatial. ETP-style planners use shortest-path distances to guide interactions between nodes, while node-level step embeddings provide individual visit-history cues~\cite{an2024etpnav,ye2025etpr1}. These representations do not explicitly distinguish when two locations were first discovered from when they were most recently observed. This distinction matters when an agent returns to an earlier branch: a frontier discovered early may have just been observed again, whereas another frontier of similar age has remained unobserved throughout the intervening exploration. Spatial proximity and a single temporal ordering cannot fully describe these different histories.

Our key idea is to represent exploration history through two complementary, directed relations between online graph nodes: \emph{first-discovery relations} and \emph{last-observation relations}. The former describe the relative order and intervals in which nodes enter the map; the latter reflect subsequent observation updates. Figure~\ref{fig:teaser} illustrates their distinction. Jointly modeling these relations provides temporal context for comparing candidate frontiers and interpreting revisits. Beyond defining the relations, a central challenge is to learn how they should contribute to instruction-conditioned navigation decisions.

To this end, we propose \textbf{ST2Nav}, a spatio-temporal relation learning framework for online topological navigation. Instead of relying solely on hard timestamp lookups, \textbf{Masked Temporal Relation Recovery (MTR)} forces node representations to capture evolving exploration dynamics by reconstructing masked node-pair intervals from visual-linguistic context. Its predicted distributions form differentiable soft relation embeddings in \textbf{Spatio-Temporal Graph-Aware Self-Attention (ST-GASA)}, bridging temporal recovery and spatial graph attention so that action supervision directly shapes the learned temporal manifold.

Experiments on R2R-CE and RxR-CE, together with real-robot deployment, demonstrate the effectiveness of ST2Nav. Our contributions are threefold:
\begin{itemize}
\item We introduce a dual-temporal representation that captures directed discovery-time and last-observation-time relations in online topological maps.
\item We develop MTR and ST-GASA to couple temporal relation recovery with navigation planning through differentiable soft relation embeddings.
\item We evaluate ST2Nav on two VLN-CE benchmarks and a real robot, with ablations and trajectory analyses examining its relation modeling and planning behavior.
\end{itemize}

\begin{figure*}[t]
\centering
\includegraphics[width=0.95\textwidth]{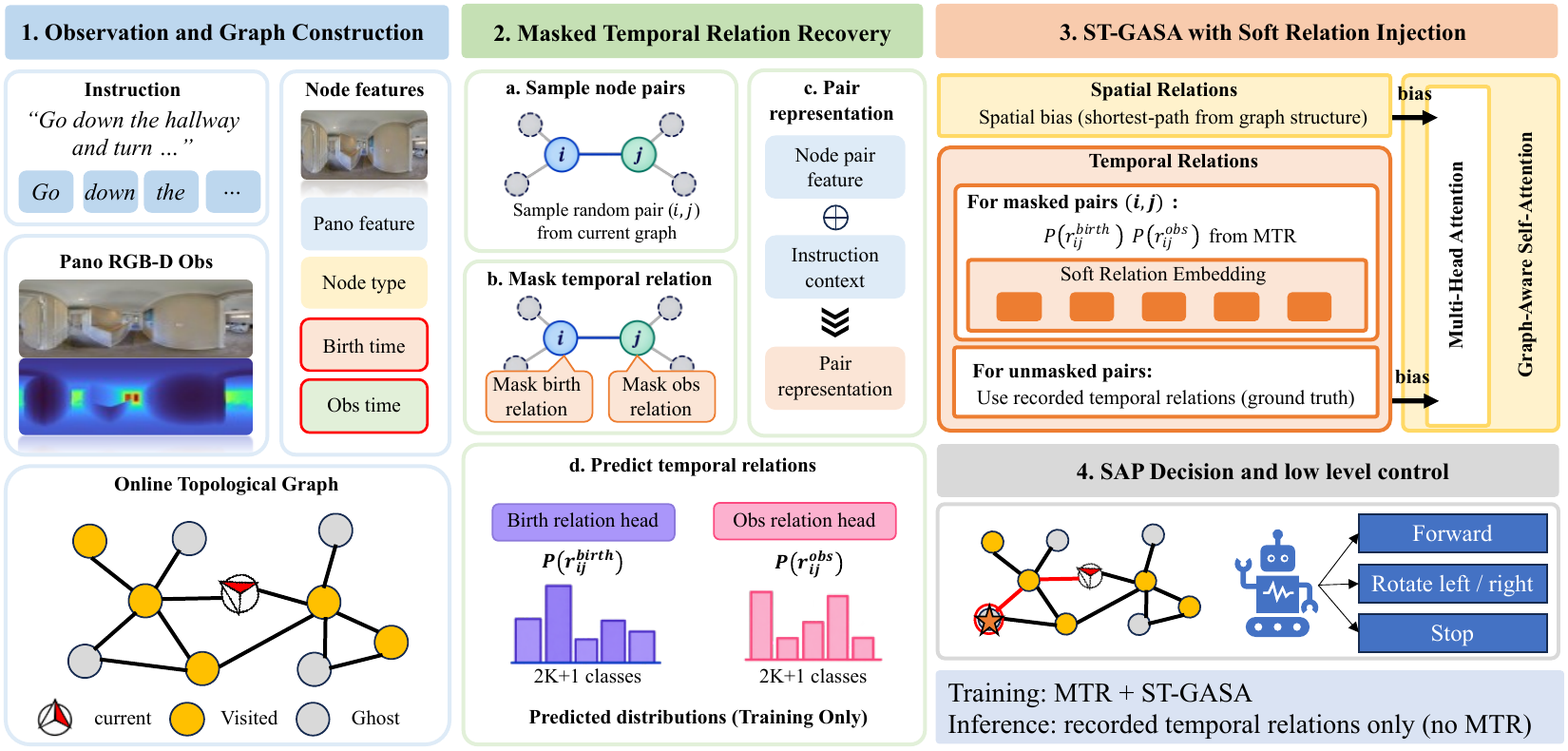}
\caption{\textbf{Overview of ST2Nav.} During training, MTR recovers discovery and last-observation relations for sampled node pairs. The predicted distributions form soft relation embeddings that are injected into ST-GASA together with shortest-path spatial biases. Unmasked pairs retain their recorded relations. The resulting graph-language features support frontier selection and low-level execution. At inference, ST-GASA uses recorded temporal relations and the MTR recovery heads are bypassed.}
\label{fig:overview}
\end{figure*}

\section{Related Work}
\label{sec:related}
\subsection{VLN in Continuous Environments}
VLN-CE extends instruction following from a predefined viewpoint graph to continuous navigation with low-level motion~\cite{anderson2018vln,krantz2020beyond,ku2020rxr,krantz2021waypoint,hong2022bridging,krantz2022sim2sim}. Recent VLM-based approaches exploit multimodal pretraining for navigation~\cite{zhou2024navgpt,chen2024mapgpt,zheng2024navillm,zhang2024navid}. Uni-NaVid unifies multiple embodied navigation tasks in a video-based action model~\cite{zhang2025uninavid}, while VLN-R1 explores reinforcement fine-tuning~\cite{qi2025vlnr1}. StreamVLN manages streaming history through slow-fast context modeling~\cite{wei2025streamvln}, and JanusVLN separates semantic and spatial implicit memories~\cite{zeng2026janusvln}. These methods highlight the importance of preserving useful historical context alongside semantic understanding~\cite{hong2021recurrent,chen2021hamt,krantz2023iterative}.

A complementary line of work uses structured spatial memory and hierarchical planning~\cite{wang2023gridmm}. Topological Planning with Transformers and DUET establish graph-based planning and global--local reasoning for VLN~\cite{chen2021topological,chen2022duet}. For continuous navigation, ETPNav incrementally constructs a graph from predicted waypoints and executes global plans with an obstacle-aware controller~\cite{an2024etpnav}. BEVBert develops multimodal map pretraining~\cite{an2023bevbert}; HNR and g3D-LF improve spatial representations through neural-radiance lookahead and language-aligned 3D feature fields~\cite{wang2024hnr,wang2025g3dlf}. ETP-R1 advances graph-based navigation through large-scale joint pretraining and closed-loop reinforcement fine-tuning~\cite{ye2025etpr1}. ST2Nav builds on this hierarchical framework and focuses on learning temporal relations for graph planning.

\subsection{Temporal Relations and Navigation Memory}
Relative-position attention and structural graph encodings provide mechanisms for incorporating relations into Transformer reasoning~\cite{shaw2018relative,ying2021graphormer}. In VLN, HOP studies history- and order-aware pretraining~\cite{qiao2022hop}, Memory-Adaptive VLN selects useful historical information~\cite{he2024memoryadaptive}, and temporal-spatial object modeling considers relations among observed objects~\cite{huang2024temporalspatial}. CoMaR constructs a directed procedural graph and encodes route sequences alongside a spatial graph to align navigation procedures with instructions~\cite{hou2026comar}. ST2Nav instead models two directed temporal differences between online topological nodes, distinguishing first discovery from subsequent observation updates within graph attention.

Masked prediction is widely used to learn contextual representations~\cite{devlin2019bert}, including multimodal and history-aware representations for navigation~\cite{an2023bevbert,qiao2022hop,hao2020prevalent,guhur2021airbert}. MTR applies this principle to node-pair temporal relations. Its recovered distributions directly enter the navigation computation as soft relation embeddings, connecting relation recovery to action supervision through the same planning forward pass.

\section{Method}
\label{sec:method}

\subsection{Overview and Temporal Representation}
\label{sec:graph}
We build on the ETP-style hierarchical VLN-CE framework~\cite{an2024etpnav,ye2025etpr1}. Given an instruction $\mathcal I=(w_1,\ldots,w_L)$ and panoramic RGB-D observations, the agent maintains an online graph $\mathcal G_t=(\mathcal V_t,\mathcal E_t)$ at high-level decision step $t$. Predicted local waypoints are localized and merged into the graph, whose nodes represent current, visited, and unvisited frontier locations. A graph-language planner selects a frontier or STOP, and a low-level controller executes the plan. ST2Nav augments this planner with MTR and ST-GASA, as illustrated in Figure~\ref{fig:overview}.

\paragraph{Dual-temporal node state.} Each non-STOP node $i \in \mathcal{V}_t$ (current, visited, or unvisited frontier) stores a first-discovery time $b_i$ and last direct-observation time $o_i$, initialized as $b_i = o_i = t$ upon entering $\mathcal{G}_t$. At later planning steps, whenever an existing visited or frontier node is directly observed again, $o_i$ is refreshed to $t$ while $b_i$ stays fixed; merely traversing intermediate nodes during low-level execution or reading cached features does not update $o_i$. This aligns temporal updates with the observation--decision cycle and distinguishes refreshed frontiers from stale ones. For an ordered pair $(i, j)$, we define
\begin{equation}
\Delta^b_{ij}=b_i-b_j,\qquad \Delta^o_{ij}=o_i-o_j.
\label{eq:deltas}
\end{equation}
The signs encode temporal order and the magnitudes encode decision-step intervals. Discovery relations preserve how the graph expanded, while observation relations change as locations are seen again.

\paragraph{Signed temporal discretization.}
We apply the same signed logarithmic discretization to discovery-time and last-observation-time differences. For each relation \(r\in\{b,o\}\), the magnitude bucket and class index are defined as
\begin{equation}
\begin{aligned}
q^r_{ij}
&= \min\!\left(
    \left\lfloor \log_2\!\left(|\Delta^r_{ij}|+1\right) \right\rfloor,
    K
\right), \\
c^r_{ij}
&= K+\operatorname{sign}(\Delta^r_{ij})\,q^r_{ij}.
\end{aligned}
\label{eq:bucket}
\end{equation}
This yields \(C=2K+1\) classes, with class \(K\) representing zero difference. The sign preserves temporal order, while logarithmic bucketing provides finer resolution for short intervals and coarser resolution for longer ones. Differences with magnitude at least \(2^K-1\) are assigned to the outermost magnitude bucket.

\subsection{Masked Temporal Relation Recovery}
\label{sec:mtr}

During training, we sample a fraction $\rho$ of unordered valid non-STOP node pairs and mask both temporal relations bidirectionally, yielding $m_{ij} = m_{ji} \in \{0, 1\}$ and $m_{ii} = 0$ (excluding padding).

\paragraph{Instruction-conditioned prediction.}
MTR uses graph input embeddings $\mathbf{x}_i$ after panoramic
encoding and node aggregation, before the global graph
Transformer.
We obtain an instruction vector $\mathbf{q}$ by mean-pooling
non-padding language features and applying a linear projection
with GELU.
For each ordered node pair, we compute
\begin{equation}
\begin{aligned}
\mathbf{u}_{ij}
&= [\mathbf{x}_i;\mathbf{x}_j;
    \mathbf{x}_i\odot\mathbf{x}_j;
    \mathbf{x}_i-\mathbf{x}_j],\\
\mathbf{z}_{ij}
&= \operatorname{LN}
   \big(\psi(\mathbf{u}_{ij})+\mathbf{q}\big),
\end{aligned}
\label{eq:pair}
\end{equation}
where $[\,;\,]$ denotes concatenation, $\odot$ denotes
element-wise multiplication, and $\psi$ consists of a linear
layer, GELU, and LayerNorm.
Two independent classifiers predict the temporal relations:
\begin{equation}
\widehat{\mathbf{p}}^{\,r}_{ij}
= \softmax(\mathbf{W}_r\mathbf{z}_{ij}+\mathbf{a}_r),
\qquad r\in\{b,o\}.
\label{eq:prediction}
\end{equation}
The two tasks share the pair and instruction projections.
For masked pairs, we mask both temporal relations and omit node-level step embeddings when constructing $u_{ij}$ to prevent step-index shortcuts. Visual, spatial, and task-related information remains available for recovery.

\begin{figure}[t]
\centering
\includegraphics[width=0.93\linewidth]{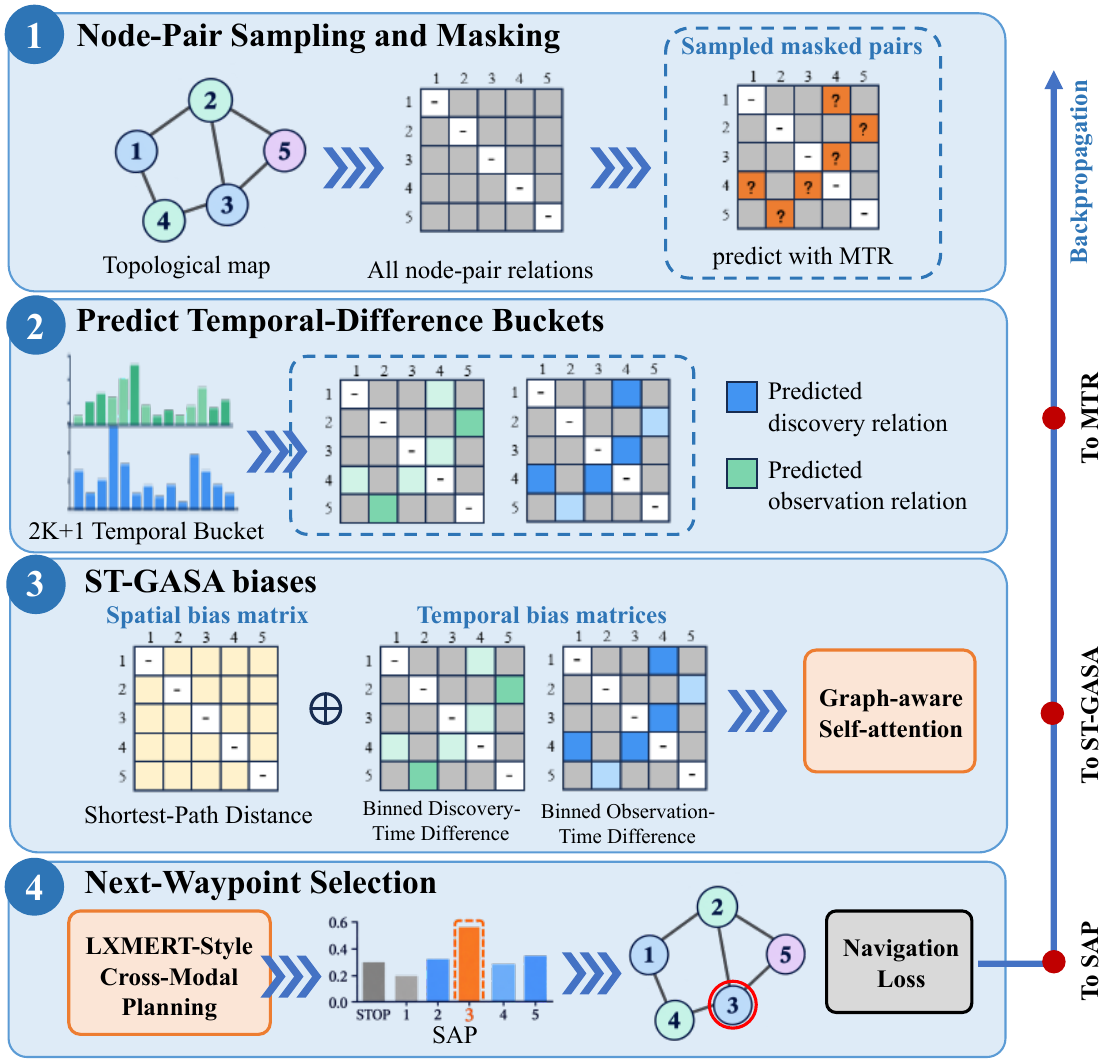}
\caption{\small{\textbf{Navigation-coupled relation learning.} MTR predicts masked temporal relations, which enter ST-GASA as soft embeddings. Navigation loss backpropagates through this connection to the recovery heads, complementing temporal classification supervision.}}
\label{fig:gradient}
\end{figure}

\paragraph{Soft relation embeddings.}
At graph layer $\ell$, embedding tables $\mathbf E_b^\ell,\mathbf E_o^\ell\in\mathbb R^{(C+1)\times d_r}$ represent the two temporal relations. The first $C$ entries represent temporal classes;
the additional entry is reserved for MASK and is unused
in probability-based recovery. For a masked pair, the predicted distribution gives a differentiable expected embedding:
\begin{equation}
\widetilde{\mathbf e}^{r,\ell}_{ij}
=\sum_{c=0}^{C-1}\widehat p^{\,r}_{ij,c}\mathbf E_r^\ell[c].
\label{eq:softembedding}
\end{equation}
The planner receives
\begin{equation}
\overline{\mathbf e}^{r,\ell}_{ij}
=(1-m_{ij})\mathbf E_r^\ell[c^r_{ij}]
+m_{ij}\widetilde{\mathbf e}^{r,\ell}_{ij}.
\label{eq:mixture}
\end{equation}
Thus, sampled pairs use recovered soft relations and other pairs use the recorded relations. The predicted distributions are shared across graph layers, whose embedding tables map them into layer-specific representations.

\subsection{Spatio-Temporal Graph-Aware Self-Attention}
\label{sec:stgasa}
ST-GASA integrates the recovered temporal relations into
graph attention by jointly encoding discovery-time and
last-observation-time relations.
At layer $\ell$, the additional temporal bias is
\begin{equation}
\begin{aligned}
\mathbf{r}_{ij}^{\ell}
&= [\overline{\mathbf{e}}_{ij}^{b,\ell};
    \overline{\mathbf{e}}_{ij}^{o,\ell}],\\
B_{ij}^{\mathrm{time},\ell,h}
&= V_{ij}\,\alpha_{\ell,h}
   [f_{\ell}(\mathbf{r}_{ij}^{\ell})]_h,
\end{aligned}
\label{eq:timebias}
\end{equation}
where $f_{\ell}$ consists of a linear layer, GELU,
LayerNorm, and a final linear projection producing one
bias per attention head.
Each layer has independent relation embeddings,
fusion parameters, and scaling factors, while the MTR
predictions are reused across layers.
We set $\alpha_{\ell,h} = \tanh(\gamma_{\ell,h})$ with $\gamma_{\ell,h}$ initialized to zero, so the temporal bias initially vanishes.

The graph-attention logits become
\begin{equation}
\begin{split}
A_{ij}^{\ell,h}
={}&
\frac{\mathbf{q}_i^{\ell,h}
      (\mathbf{k}_j^{\ell,h})^\top}{\sqrt{d_h}}\\
&+B_{ij}^{\mathrm{space}}
 +B_{ij}^{\mathrm{time},\ell,h}
 +M_{ij}^{\mathrm{pad}},
\end{split}
\label{eq:attention}
\end{equation}
where $B_{ij}^{\mathrm{space}}$ is the original
shortest-path spatial bias shared across layers and heads,
and $M_{ij}^{\mathrm{pad}}$ masks padding tokens.
The validity mask $V_{ij}$ is one only when both nodes
are valid non-STOP nodes, making the additional relation
bias zero for all STOP or padding pairs.
STOP retains its original semantic attention and
spatial-bias treatment.
ST-GASA preserves the backbone's instruction--graph
interactions and action-scoring head.

\begin{table*}[t]
\centering
\caption{\small{\textbf{Comparison on R2R-CE and RxR-CE Val-Unseen.}
IL/RL denote imitation/reinforcement learning;
Micro/Macro denote low-level actions/high-level waypoints.
S.RGB/M.RGB denote single-view/multi-view panoramic RGB observations;
Depth and Odo.\ denote depth and odometry inputs.
NE is in meters; other metrics are percentages.
Bold indicates the best result in each metric column.}}
\label{tab:main}
\small
\setlength{\tabcolsep}{3.1pt}
\renewcommand{\arraystretch}{1.08}
\resizebox{\textwidth}{!}{%
\begin{tabular}{@{}lccc cccc cccc cccc@{}}
\toprule
\multirow{2}{*}{Method}
& \multirow{2}{*}{Params}
& \multirow{2}{*}{Training}
& \multirow{2}{*}{Action Space}
& \multicolumn{4}{c}{Observation}
& \multicolumn{4}{c}{R2R-CE Val-Unseen}
& \multicolumn{4}{c}{RxR-CE Val-Unseen} \\
\cmidrule(lr){5-8}
\cmidrule(lr){9-12}
\cmidrule(l){13-16}
& & & &
S.RGB & M.RGB & Depth & Odo. &
NE$\downarrow$ & OSR$\uparrow$ & SR$\uparrow$ & SPL$\uparrow$ &
NE$\downarrow$ & SR$\uparrow$ & SPL$\uparrow$ & nDTW$\uparrow$ \\
\midrule

Uni-NaVid~\cite{zhang2025uninavid}
& 7B & IL & Micro
& $\checkmark$ & & &
& 5.58 & 53.3 & 47.0 & 42.7
& 6.24 & 48.7 & 40.9 & -- \\

VLN-R1~\cite{qi2025vlnr1}
& 7B & IL+RL & Micro
& $\checkmark$ & & &
& 7.00 & 41.2 & 30.2 & 21.8
& 10.4 & 22.3 & 17.5 & -- \\

StreamVLN~\cite{wei2025streamvln}
& 7B & IL & Micro
& $\checkmark$ & & &
& 4.73 & 65.5 & 57.4 & 51.1
& 5.72 & 53.9 & 45.1 & 63.7 \\

JanusVLN~\cite{zeng2026janusvln}
& 7B & IL & Micro
& $\checkmark$ & & &
& 4.78 & 65.2 & 60.5 & \textbf{56.8}
& 6.06 & 56.2 & 47.5 & 62.1 \\

\midrule

ETPNav~\cite{an2024etpnav}
& 0.3B & IL & Macro
& & $\checkmark$ & $\checkmark$ & $\checkmark$
& 4.74 & 64.38 & 57.16 & 49.34
& 5.97 & 53.40 & 43.58 & 60.74 \\

BEVBert~\cite{an2023bevbert}
& 0.3B & IL & Macro
& & $\checkmark$ & $\checkmark$ & $\checkmark$
& 4.62 & 67.16 & 59.22 & 49.21
& -- & -- & -- & -- \\

g3D-LF~\cite{wang2025g3dlf}
& 0.3B & IL & Macro
& & $\checkmark$ & $\checkmark$ & $\checkmark$
& 4.48 & 67.81 & 60.03 & 50.60
& -- & -- & -- & -- \\

CoMaR~\cite{hou2026comar}
& 0.7B & IL & Macro
& & $\checkmark$ & $\checkmark$ & $\checkmark$
& 4.15 & 69.82 & 63.84 & 54.58
& 5.22 & 57.39 & 47.04 & 63.96 \\

ETP-R1 (DAgger)~\cite{ye2025etpr1}
& 0.5B & IL & Macro
& & $\checkmark$ & $\checkmark$ & $\checkmark$
& 4.11 & 68.62 & 63.24 & 54.30
& 5.42 & 58.26 & 48.19 & 63.78 \\

ETP-R1 (GRPO)~\cite{ye2025etpr1}
& 0.5B & IL+RL & Macro
& & $\checkmark$ & $\checkmark$ & $\checkmark$
& 3.94 & 71.45 & 65.24 & 55.77
& 5.25 & 59.39 & 48.60 & 65.06 \\

\midrule
\rowcolor{gray!25}
\textbf{ST2Nav (DAgger)}
& 0.5B & IL & Macro
& & $\checkmark$ & $\checkmark$ & $\checkmark$
& 3.84 & 72.10 & 66.67 & 56.00
& 5.23 & 59.55 & 50.42 & 65.63 \\

\rowcolor{gray!25}
\textbf{ST2Nav (GRPO)}
& 0.5B & IL+RL & Macro
& & $\checkmark$ & $\checkmark$ & $\checkmark$
& \textbf{3.82} & \textbf{73.89} & \textbf{66.88} & 56.43
& \textbf{5.10} & \textbf{60.53} & \textbf{51.47} & \textbf{66.21} \\

\bottomrule
\end{tabular}%
}
\end{table*}

\subsection{Joint Optimization and Inference}
\label{sec:training}
The Single Action Prediction (SAP) head scores the graph-language features to obtain a policy $\pi_\theta$ over $\mathcal A_t=\mathcal F_t\cup\{\mathrm{STOP}\}$, where $\mathcal F_t$ is the set of selectable frontiers. For expert targets $a_t^*$ at valid training steps $\mathcal T$, the imitation objective is
\begin{equation}
\mathcal L_{\mathrm{SAP}}=-\frac{1}{|\mathcal T|}\sum_{t\in\mathcal T}
\log\pi_\theta(a_t^*\mid\mathcal I,\mathcal G_t).
\label{eq:sap}
\end{equation}
Let $\mathcal M$ collect masked directed pairs across these steps. MTR is supervised by the recorded temporal labels:
\begin{equation}
\mathcal L_r=-\frac{1}{|\mathcal M|}\sum_{(t,i,j)\in\mathcal M}
\log\widehat p^{\,r}_{t,ij,c^r_{t,ij}},\qquad r\in\{b,o\}.
\end{equation}
The combined objective is
\begin{equation}
    \mathcal{L} = \mathcal{L}_{\mathrm{SAP}} + \lambda_{\mathrm{MTR}}\left(\lambda_b\mathcal{L}_b + \lambda_o\mathcal{L}_o\right),
    \label{eq:joint_loss}
\end{equation}
where $\lambda_{\mathrm{MTR}}$ controls the overall contribution of temporal relation recovery, while $\lambda_b$ and $\lambda_o$ weight the discovery-time and last-observation-time recovery losses, respectively.

The recovery term is zero when no valid pairs are masked. Through Equation~\ref{eq:softembedding}, action gradients from SAP backpropagate through ST-GASA into MTR (Figure~\ref{fig:gradient}), yielding two synergistic benefits over static label lookup: (1) it regularizes upstream node representations $\mathbf{x}_i$ before the graph Transformer to encode instruction-relevant exploration dynamics, and (2) replacing hard class indices with predicted soft expectations $\widetilde{\mathbf{e}}_{ij}^{r,\ell}$ acts as context-aware distributional smoothing across temporal buckets, preventing the embedding tables $\mathbf{E}_r^\ell$ from overfitting to discrete bin boundaries.

At inference, masking and the MTR heads are disabled; the planner directly queries the well-shaped embedding tables using recorded labels, $\bar{\mathbf{e}}_{ij}^{r,\ell} = \mathbf{E}_r^\ell[c_{ij}^r]$. This retains the learned spatio-temporal representations while eliminating the recovery branch's computational cost.
\section{Experiments}
\label{sec:experiments}

\subsection{Experimental Setup}
\label{sec:setup}
\paragraph{Datasets and metrics.}
We evaluate on the Val-Unseen splits of R2R-CE and RxR-CE~\cite{anderson2018vln,ku2020rxr,krantz2020beyond}. R2R-CE uses concise English instructions and shortest-path reference routes, whereas RxR-CE contains longer multilingual instructions and routes that emphasize instruction fidelity. Both benchmarks evaluate navigation in unseen Matterport3D environments~\cite{chang2017matterport3d}. We report Navigation Error (NE), Oracle Success Rate (OSR), Success Rate (SR), and Success weighted by Path Length (SPL)~\cite{anderson2018evaluation}. For RxR-CE, we additionally report normalized Dynamic Time Warping (nDTW) to measure reference-route fidelity~\cite{ilharco2019ndtw}. All ablations use R2R-CE Val-Unseen.

\paragraph{Implementation details.} We initialize the backbone from ETP-R1's pretrained weights~\cite{ye2025etpr1} and fine-tune ST2Nav using DAgger-based imitation learning~\cite{ross2011dagger} on the standard benchmark training splits. Training runs on two NVIDIA RTX 4090 GPUs with AdamW. The visual and language encoders and the waypoint predictor are frozen, while the planner and the added modules are optimized. All trainable parameter groups use a peak learning rate of $10^{-5}$, with linear warmup followed by cosine decay to $10^{-6}$. We train for 30,000 iterations on R2R-CE and 15,000 iterations on RxR-CE, with warmup over the first 500 and 1,000 iterations, respectively. The teacher-action sampling probability starts at 0.75 and decreases every 2,000 iterations on R2R-CE and every 3,000 iterations on RxR-CE; it is set to zero once it falls below 0.15. We set $\lambda_{\mathrm{MTR}}=0.1$ and $\lambda_b=\lambda_o=0.5$ for all experiments, assigning equal weight to the two temporal recovery objectives. We evaluate the final DAgger checkpoint for each benchmark and additionally report results after GRPO post-training. Unless otherwise specified, subsequent analyses use ST2Nav (DAgger). We evaluate all compared topological baselines using their publicly available checkpoints under the same experimental environment and evaluation protocol.

\subsection{Comparison with Existing Methods}
\label{sec:mainresults}
\paragraph{R2R-CE.} ST2Nav (DAgger) achieves 3.84\,m NE, 72.10\% OSR, 66.67\% SR, and 56.00\% SPL on R2R-CE Val-Unseen. Compared with ETP-R1 trained using the same DAgger protocol, ST2Nav improves SR from 63.24\% to 66.67\% and SPL from 54.30\% to 56.00\%, demonstrating the benefit of incorporating temporal relation learning into topological planning. Notably, using imitation learning alone, ST2Nav also surpasses ETP-R1 (GRPO) in NE, OSR, and SR, with a 1.43-percentage-point SR gain and comparable SPL. Additional GRPO post-training increases SR to 66.88\% and SPL to 56.43\%, yielding the best NE, OSR, SR, and SPL among the compared topological planners.

\paragraph{RxR-CE.} ST2Nav (DAgger) improves over ETP-R1 (DAgger) by 1.29 percentage points in SR, 2.23 in SPL, and 1.85 in nDTW. It also exceeds ETP-R1 (GRPO) by 1.82 points in SPL and 0.57 in nDTW, demonstrating improved path efficiency and reference-route fidelity on longer routes. GRPO post-training further raises SPL to 51.47\% and nDTW to 66.21, the highest among the compared methods. Together with the R2R-CE results, these gains support the effectiveness of navigation-coupled temporal relations across different route and instruction characteristics.

\begin{table}[t]
\centering
\caption{\small{\textbf{Component ablations on R2R-CE Val-Unseen.}}}
\label{tab:modules}
\small
\setlength{\tabcolsep}{3.1pt}
\begin{tabular}{lrrrr}
\toprule
Configuration & NE$\downarrow$ & OSR$\uparrow$ & SR$\uparrow$ & SPL$\uparrow$\\
\midrule
w/o MTR and ST-GASA & 4.11 & 68.62 & 63.24 & 54.30\\
w/o ST-GASA & 4.08 & 68.57 & 63.13 & 53.96\\
w/o MTR & 3.96 & 69.82 & 64.60 & 54.96\\
MTR w/o injection & 3.94 & 69.55 & 64.87 & 55.10\\
\midrule
\rowcolor{gray!25}
\textbf{ST2Nav full} & \textbf{3.84} & \textbf{72.10} & \textbf{66.67} & \textbf{56.00}\\
\bottomrule
\end{tabular}
\end{table}

\begin{table}[t]
\centering
\caption{\small{\textbf{Temporal-input ablations on R2R-CE Val-Unseen.} Both MTR objectives are retained. Birth/obs denote first discovery/last observation.}}
\label{tab:temporal}
\small
\setlength{\tabcolsep}{4pt}
\begin{tabular}{lrrrr}
\toprule
Configuration & NE$\downarrow$ & OSR$\uparrow$ & SR$\uparrow$ & SPL$\uparrow$\\
\midrule
w/o birth and obs & 4.08 & 68.57 & 63.13 & 53.96\\
w/o birth & 4.48 & 67.94 & 63.14 & 53.73\\
w/o obs & 4.30 & 68.25 & 63.63 & 53.05\\
\midrule
\rowcolor{gray!25}
\textbf{ST2Nav full} & \textbf{3.84} & \textbf{72.10} & \textbf{66.67} & \textbf{56.00}\\
\bottomrule
\end{tabular}
\end{table}

\begin{figure}[t]
\centering
\scalebox{1}[0.8]{%
    \includegraphics[width=\linewidth]{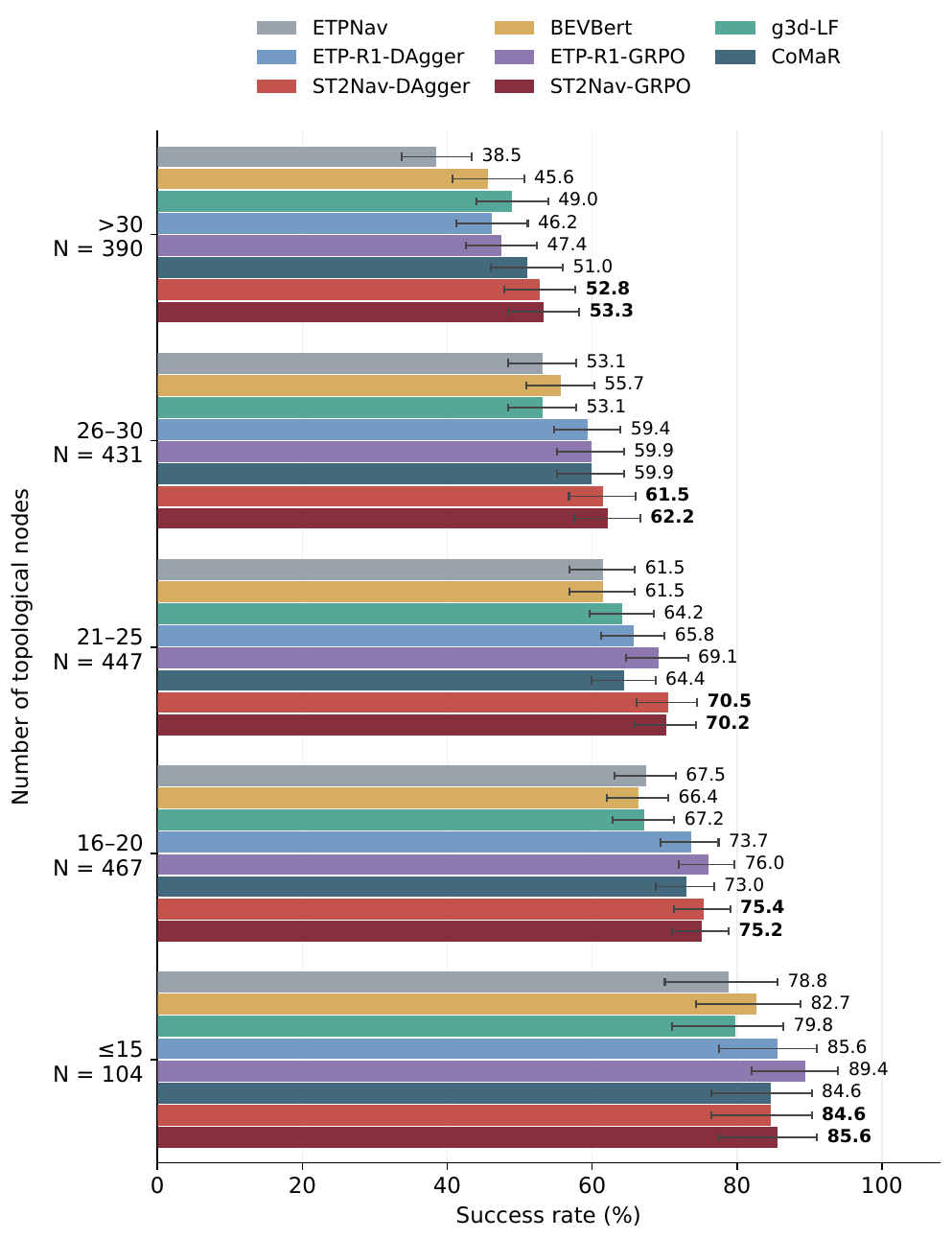}%
}
\caption{\textbf{Navigation performance across topological graph sizes on R2R-CE Val-Unseen.} Eight configurations are compared by node count. $N$ denotes the number of episodes per group. Error bars indicate 95\% confidence intervals.}
\label{fig:graphsize}
\end{figure}

\begin{figure*}[t]
\centering
\scalebox{1}[0.85]{%
    \includegraphics[width=0.75\textwidth]{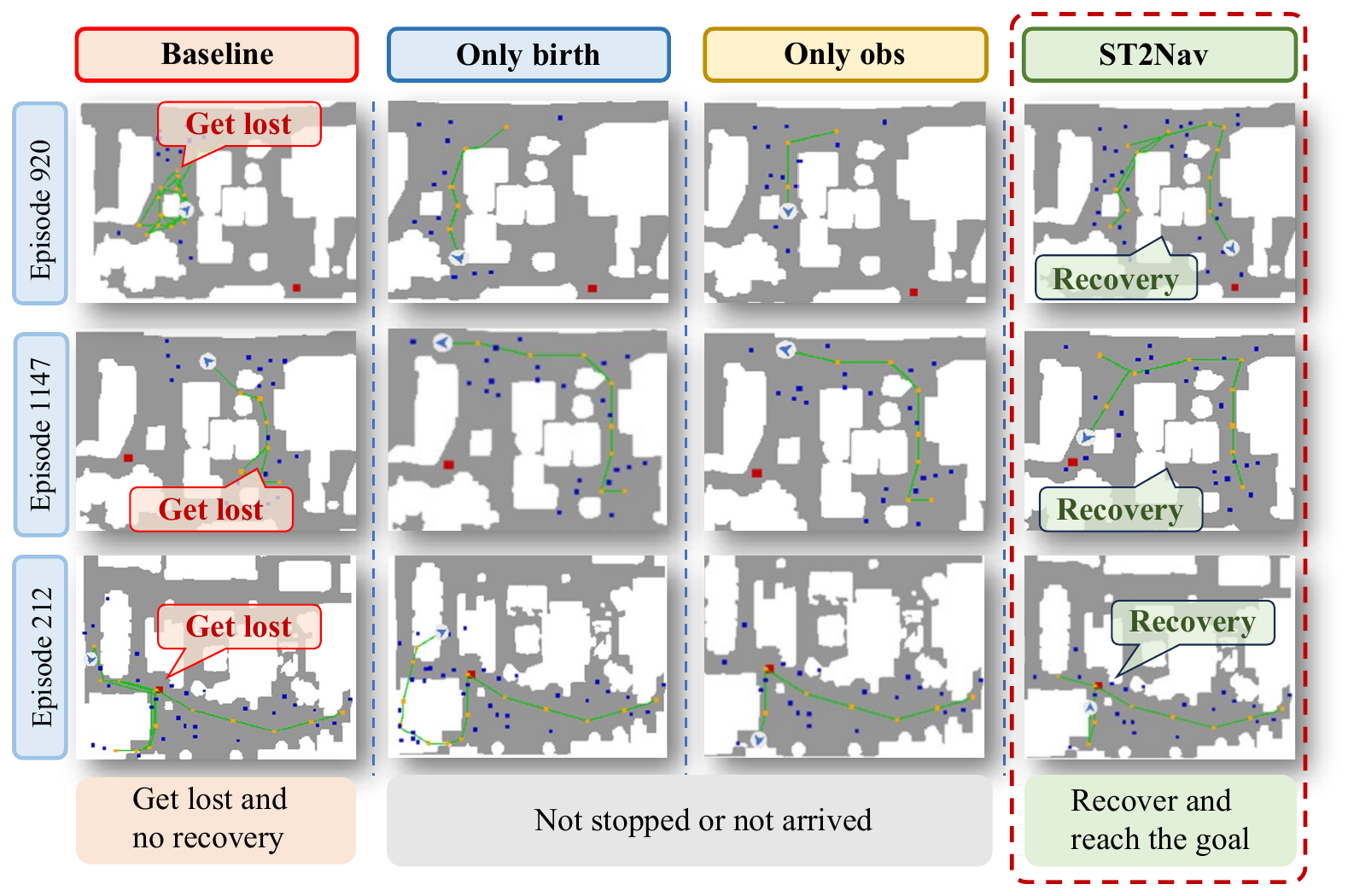}%
}
\caption{\small{\textbf{Qualitative navigation examples} comparing the backbone, discovery-only, observation-only, and full ST2Nav models. Only full ST2Nav successfully completes all three episodes.}}
\label{fig:trajectories}
\end{figure*}

\subsection{Ablation Study}
\label{sec:ablation}

All ablation variants are initialized from ETP-R1's pretrained weights and fine-tuned with DAgger for 30,000 iterations, with the final checkpoint evaluated, following the same protocol as the main experiments.

\paragraph{Main components.}
Table~\ref{tab:modules} examines the roles of MTR and ST-GASA. Removing both modules recovers the spatial backbone. Without ST-GASA, MTR is retained only as an auxiliary recovery task on the backbone, yielding performance close to the backbone control. Without MTR, ST-GASA uses recorded temporal relations and is trained solely by navigation supervision, improving SR from 63.24\% to 64.60\%. This shows that explicit temporal encoding already benefits planning, while auxiliary recovery alone provides little benefit.

To examine the coupling between the two modules, \emph{MTR w/o injection} retains ST-GASA with recorded temporal relations and trains MTR as an auxiliary task, but does not feed its predictions into graph attention. Navigation gradients therefore do not reach the MTR predictions through relation injection. This configuration provides only modest gains over ST-GASA alone. The full model instead injects differentiable soft relation embeddings derived from MTR predictions, allowing navigation supervision to directly shape the recovered relations. It improves SR and SPL over the no-injection variant by 1.80 and 0.90 percentage points, respectively, supporting the benefit of coupling temporal recovery with its use in planning.

\begin{table}[t]
\centering
\caption{\textbf{Parameter sensitivity on R2R-CE Val-Unseen.} $\rho$ denotes the masked-pair ratio, and $K$ determines the number of signed temporal classes, $C=2K+1$. The default configuration is $\rho=0.15$ and $K=3$.}
\label{tab:sensitivity}
\small
\setlength{\tabcolsep}{5pt}
\begin{tabular}{ccrrrr}
\toprule
$\rho$ & $K$ & NE$\downarrow$ & OSR$\uparrow$ & SR$\uparrow$ & SPL$\uparrow$ \\
\midrule
0.15 & 1 & 4.03 & 70.89 & 64.10 & 54.32 \\
0.15 & 2 & 3.99 & 71.64 & 65.27 & 55.33 \\
0.30 & 3 & 4.63 & 67.75 & 62.93 & 52.26 \\
0.05 & 3 & 3.96 & 69.87 & 64.60 & 54.97 \\
\midrule
\rowcolor{gray!25}
\textbf{0.15} & \textbf{3} & \textbf{3.84} & \textbf{72.10} & \textbf{66.67} & \textbf{56.00} \\
\bottomrule
\end{tabular}
\end{table}

\noindent\textbf{Dual-temporal relations.} Table~\ref{tab:temporal} evaluates the temporal inputs injected into ST-GASA while retaining both MTR objectives. Removing both inputs corresponds to \emph{w/o ST-GASA} in Table~\ref{tab:modules}. Notably, injecting either relation alone yields limited SR gains over the auxiliary-only baseline while worsening NE and SPL. This pattern suggests that a single temporal view provides incomplete exploration context: discovery-only input omits subsequent observation updates, while observation-only input does not preserve the original discovery order. Jointly modeling both relations resolves this ambiguity, boosting SR by 3.53 and 3.04 percentage points over the observation-only and discovery-only variants, respectively, and confirming their strict complementarity for frontier comparison.

\begin{table}[t]
\centering
\caption{\small{\textbf{Inference time analysis on R2R-CE Val-Unseen.} Baseline is ETP-R1 trained with DAgger. MTR and Recorded denote ST2Nav using predicted and recorded temporal relations, respectively. Recorded is our default. Avg. reports time per episode.}}
\label{tab:inference_time}
\small
\setlength{\tabcolsep}{2pt}
\begin{tabular}{@{}lcccccc@{}}
\toprule
Infer & NE$\downarrow$ & OSR$\uparrow$ & SR$\uparrow$ & SPL$\uparrow$ & \shortstack{Total$\downarrow$ (s)} & \shortstack{Avg./Ep.$\downarrow$ (s)} \\
\midrule
Baseline & 4.11 & 68.62 & 63.24 & 54.30 & \textbf{697.434} & \textbf{0.379} \\
MTR & 3.84 & \textbf{72.16} & \textbf{66.88} & \textbf{56.11} & 816.18 & 0.444 \\
\rowcolor{gray!25}
Recorded & 3.84 & 72.10 & 66.67 & 56.00 & 729.272 & 0.397 \\
\bottomrule
\end{tabular}
\end{table}

\begin{figure*}[t]
\centering
\scalebox{1}[0.85]{%
    \includegraphics[width=0.80\textwidth]{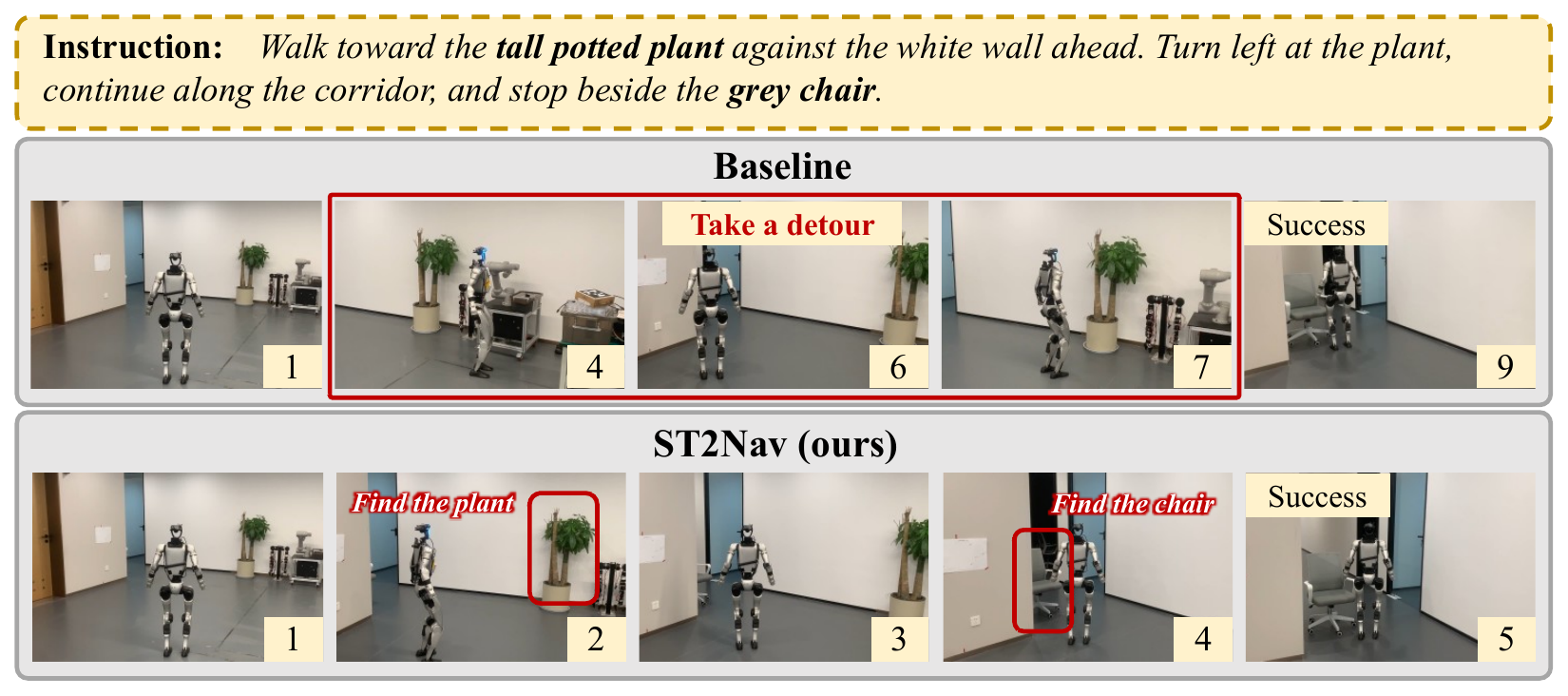}%
}
\caption{\textbf{Real-world navigation on a Unitree G1} with the same instruction and starting position. Numbers indicate high-level decision rounds. Both methods terminate through their own STOP predictions without human intervention.}
\label{fig:realrobot}
\end{figure*}

\label{sec:sensitivity}
\paragraph{Masking and temporal resolution.} Table~\ref{tab:sensitivity} varies the temporal discretization parameter $K$ and masked-pair ratio $\rho$. With $\rho=0.15$ fixed, $K=1$ distinguishes only negative, zero, and positive temporal differences, while larger $K$ further separates their magnitudes. Increasing $K$ from 1 to 3 improves SR by 2.57 percentage points, supporting the value of temporal intervals beyond ordering alone. With $K=3$ fixed, a low masking ratio leaves most pairs represented by recorded relations and exposes fewer pairs to recovery-based planning, whereas a high ratio makes the planner rely more heavily on predicted relations during training. The intermediate ratio performs best, suggesting a balance between learning from recovered relations and retaining reliable temporal context. We adopt $K=3$ and $\rho=0.15$, which achieve the best results among the tested settings.

\paragraph{Inference efficiency.}
Recorded-relation inference adds only 4.6\% total runtime over ETP-R1 (DAgger) (Table~\ref{tab:inference_time}). Running MTR at inference improves SR and SPL by just 0.21 and 0.11 percentage points, respectively, at higher computational cost. We therefore use recorded relations by default, retaining comparable performance while reducing total runtime by 10.6\% relative to MTR-based inference.

\subsection{Planning Analysis}
\label{sec:graphsize}

\paragraph{Performance across topological graph sizes.}
Figure~\ref{fig:graphsize} compares eight navigation configurations across graph sizes using their complete Val-Unseen results. Larger graphs accumulate more locations during exploration, requiring the planner to compare more alternatives and interpret their exploration histories. Both ST2Nav variants outperform all six comparison methods in the three groups with more than 20 nodes. In the largest group, ST2Nav (DAgger) achieves 52.8\% SR, exceeding ETP-R1 (GRPO) and CoMaR by 5.4 and 1.8 percentage points, respectively; ST2Nav (GRPO) reaches 53.3\%. These results support distinguishing when locations were first discovered from when they were last observed as the map expands. Combining both temporal cues with spatial connectivity provides richer exploration context for planning over large topological maps.

\paragraph{Qualitative trajectories.}
\label{sec:qualitative}
Figure~\ref{fig:trajectories} shows three episodes where the backbone explores unproductive branches and single-relation variants fail to reach the goal or stop correctly. Full ST2Nav redirects exploration and succeeds in all three, illustrating how joint temporal modeling supports recovery from earlier route choices.

\subsection{Real-World Evaluation}
\label{sec:robot}

\paragraph{Setup.} We deploy ST2Nav on a Unitree G1 humanoid robot equipped with two vertically oriented Intel RealSense D435i cameras to provide a vertical field of view of $90^\circ$. Upon reaching each navigation node, the robot rotates in place to capture RGB-D observations at 12 headings spaced $30^\circ$ apart. The captured views are stitched into panoramic inputs matching the observation configuration used in simulation. Panorama reconstruction and policy inference run on an external computer equipped with a single NVIDIA RTX 4090 GPU, while the onboard controller executes the selected waypoints. We directly use the simulation-trained weights from our main experiments without any additional fine-tuning.

\paragraph{Results.}
We compare ST2Nav with ETP-R1 trained under the same DAgger protocol, deploying both models without additional real-world fine-tuning. From the same starting position and instruction, both models successfully reach the target and terminate through their own STOP predictions (Figure~\ref{fig:realrobot}). The baseline detours near the plant and requires nine high-level decisions, whereas ST2Nav follows a more direct route to the target chair in five decisions. This example demonstrates successful transfer of ST2Nav to real-world navigation and illustrates its potential to reduce unnecessary exploration during planning.
\section{Conclusion}
\label{sec:conclusion}
We presented ST2Nav, which models directed discovery-time and last-observation-time relations for online topological navigation. MTR supplies differentiable soft relation embeddings to ST-GASA, coupling temporal recovery with navigation supervision. At inference, the planner directly uses recorded temporal relations without executing the recovery heads. Experiments on R2R-CE and RxR-CE, together with ablations and real-robot deployment, demonstrate the effectiveness of this coupled formulation for navigation and route selection.

\section*{LLM Usage Statement}
OpenAI Codex assisted with manuscript drafting and editing, mathematical exposition, translation, reference organization, and LaTeX typesetting using author-provided materials. It did not run navigation experiments or generate the reported measurements. The authors take responsibility for the final methods, experimental results, figures, and manuscript.

{\small
\bibliographystyle{ieeenat_fullname}
\bibliography{main}
}
\end{document}